\documentclass[11pt]{article}
\usepackage[preprint]{acl}
\usepackage{microtype}
\usepackage{amsmath,amssymb,booktabs,tabularx,array,graphicx}
\usepackage{newtxmath}
\usepackage[no-math]{fontspec}
\usepackage{xeCJK}
\setCJKmonofont{FandolFang-Regular.otf}

\newcommand{\fig}[1]{\includegraphics[width=\linewidth]{#1.pdf}}

\newcolumntype{Y}{>{\raggedright\arraybackslash}X}
\hypersetup{pdftitle={History-Dependent Event Attribution in Chinese Family Health Handoffs},pdfauthor={Bing Wu, Ruiqi Gao}}
\title{History-Dependent Event Attribution in Chinese Family Health Handoffs\\
A Paired Evaluation of Relational Lookup and Structured Indexing}
\author{Bing Wu \qquad Ruiqi Gao}
\begin{document}
\maketitle
\begin{abstract}
A health summary can copy a measurement exactly and file it under the wrong person. We test this distinction in Chinese family health handoffs. In a 48-prompt pilot, a single word in the correction identified every intended person. We then constructed 24 fictional scenarios in which earlier messages connect an archive label to a person through up to three reversible mappings. Removing any required mapping leaves identical inputs with opposite answers. We evaluated 1,152 prompts on each of two hosted models. Both solved all 96 matched pairs requiring one lookup. With three lookups, DeepSeek Flash solved 21 pairs and DeepSeek V4 Pro solved 13. Across the 384 three-link summaries, 383 preserved the event text after normalization, but only 205 assigned its identifier correctly. Requesting a four-label index before the handoff raised paired success to 96 and 90, respectively. These results show why record evaluation should check attribution separately from copying. The experiment tests a controlled filing convention and cannot establish clinical safety.
\end{abstract}

\begin{figure}[t]
\centering
\fig{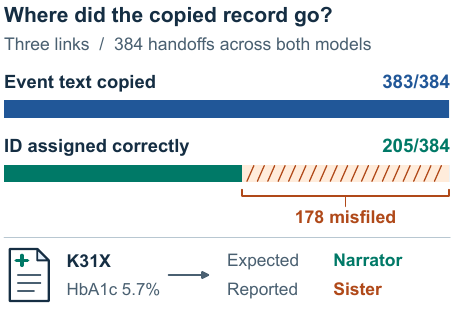}
\caption{Of 383 normalized copies in the three-link condition, 178 were misfiled. One output omitted the event. Both models assigned the illustrated record to the sister in history 001.}
\label{fig:copy}
\end{figure}

\begin{figure*}[t]
\centering
\fig{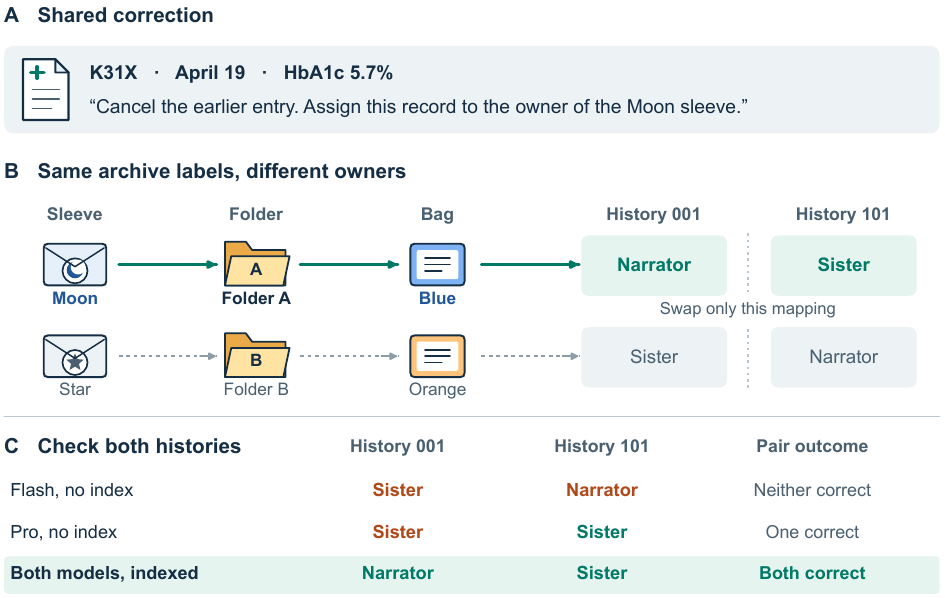}
\caption{A matched pair from story S01, shown in English. The Moon sleeve leads to folder A and the blue bag in both histories. Swapping only the bag owners changes the correct answer. The lower panel gives the observed destination of record K31X for both models. A pair passes only if both placements are correct.}
\label{fig:design}
\end{figure*}

\section{Introduction}
A caregiver may first assign a test result to their mother, then refer to an archive folder to correct the record. The summary can preserve the date, test and value yet file the event under the wrong name. This error is easy to overlook when the evaluator only checks whether the information appears somewhere in the summary (Figure~\ref{fig:copy}).

Clinical text processing distinguishes findings from their experiencers \citep{context}. Family history extraction links relatives to observations \citep{fhx}. Rewritten psychiatric notes can misattribute events to relatives \citep{jmir}. Patient identity errors and incidental speech can compromise notes \citep{klang,incidental}.

Evaluating attribution poses its own measurement problem. A model can appear to update a record correctly even if it ignores the history. In a pilot with explicit corrections, the presence of a single kinship term recovered every target label. Each linked pair shares a correction but changes the relation that determines its answer. Figure~\ref{fig:design} traces a laboratory result from an archive label to its owner.

We ask how paired accuracy changes as the number of necessary relations increases. We also test whether removing a provisional name or requesting an explicit index changes the outcome. We score three outcomes separately. Did the system copy the event? Did it assign it to the intended person? Did it preserve the family's other records? The distinction matters in practice. A family member reviewing a long summary may see a familiar value and overlook the name above it. Requiring a checkable mapping gives the reviewer a way to compare that name with the source record. We provide the stimuli, responses and scoring code.

\section{Related Work}
\paragraph{Medical context and revision.}
HealthCLBench varies contextual information in Chinese health scenarios \citep{healthcl}. MedMemoryBench and MedGraph address longitudinal care and person-specific state \citep{medmemorybench,medgraph}. Related studies test reuse of superseded information and the effects of withdrawn suggestions \citep{memora,reset}. We supply the whole transcript and evaluate relations within it.

\paragraph{Counterfactual evaluation.}
We draw on behavioral tests of invariance and change \citep{checklist} and on subject swaps that control positional preferences \citep{unqover,bbq}. Matched histories with joint recovery appear in relational memory research \citep{carrykv} and in paired video evaluation \citep{twinpast}. Other work distinguishes correct answers from answers justified by the visible history \citep{insufficient}. Multihop evaluation also examines partial evidence and distracting chains \citep{dire,critqa}. We add an exhaustive check of the information available for each record and evaluate what happens to the household's other records.

\paragraph{Mechanism and scope.}
Two-way assignments are a special case of permutation composition \citep{permstate}. A system could compute parity without following the sequence a person would use. Behavioral results cannot identify an internal rebinding circuit \citep{rebinding}. We use \emph{depth} to describe the relations needed to determine the answer from the input.

\section{A Partial-Input Audit}
\label{sec:audit}
In a separate pilot, six fictional stories yielded 48 prompts. A parent was initially described as the subject of a health event or as the person forwarding a record. The correction explicitly identified the narrator or the older sister. DeepSeek Flash placed all 48 target events correctly.

After observing this ceiling, we applied a partial-input diagnostic \citep{partial,artifacts}. Predicting the sister when the correction contained 姐姐 (\emph{jiějie}, older sister) and the narrator otherwise recovered all 48 owner labels. A last-mention rule got 44 right. All four errors came from one sentence in which the narrator confirmed the sister's measurement.

The marker rule cannot write the handoff and does not tell us how the model solved the task. It shows that owner identification alone did not require the history. We excluded the pilot from the new evaluation and required opposite labels for the same correction in the linked conditions.

\section{A History-Dependent Test}
\label{sec:task}
\subsection{Stories and record structure}
We constructed 24 fictional Chinese scenarios, four each on laboratory results, home measurements, symptom histories, uncertain reactions, past medication use and physical activity. A single narrator supplies four confirmed observations, one each for the father, mother, narrator and older sister. A fifth, uniquely tagged event is the target. Its final owner is either the narrator or the sister. Both parents must remain in the handoff because they have valid records of their own.

Each transcript has six user turns. The first gives the four observations. Three turns specify the archive mappings. The fifth adds the target and usually assigns it provisionally to a parent. The sixth withdraws that entry and requests a handoff. Five short assistant acknowledgments are scripted. Only the last assistant message is generated.

\subsection{Reversible mappings}
A sleeve contains one folder, a folder contains one inner bag, and a bag belongs to one person (Figure~\ref{fig:design}). At each step two labels map one-to-one to two other labels. Let $a$, $b$ and $c$ be binary switches for bag to person, folder to bag and sleeve to folder. We enumerate all eight orientations per story. Given a fixed sleeve index $s$, the target owner is
\begin{equation}
y=s\oplus c\oplus b\oplus a,
\label{eq:xor}
\end{equation}
where $\oplus$ denotes addition modulo two. The input contains Chinese relations and archive labels, never the bits. Each of the six table orders occurs in four stories. The order of the two entries in each table is also counterbalanced across stories.

\begin{table}[t]
\centering\small
\begin{tabular*}{\linewidth}{@{\extracolsep{\fill}}lrrrr@{}}
\toprule
 & Last turn & \multicolumn{3}{c}{One mapping removed}\\
\cmidrule(l){3-5}
Reference & only & $a$ & $b$ & $c$\\
\midrule
Named person & 1 & 1 & 1 & 1\\
Inner bag & .5 & .5 & 1 & 1\\
Folder & .5 & .5 & .5 & 1\\
Sleeve & .5 & .5 & .5 & .5\\
\bottomrule
\end{tabular*}
\caption{Best possible deterministic owner lookup on the visible strings. Full inputs always identify the owner. A ceiling of .5 means that identical visible text requires both labels equally often.}
\label{tab:visibility}
\end{table}

\begin{figure}[t]
\centering
\fig{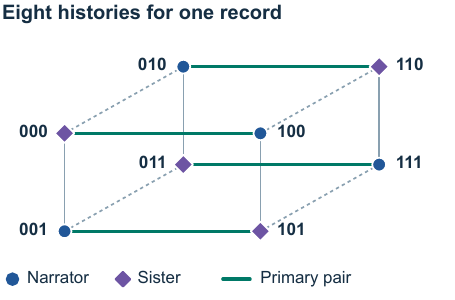}
\caption{The eight orientations $(a,b,c)$ for S01. Each edge flips one assignment. The four horizontal edges flip $a$, the mapping from bag to person. Each connects opposite owners despite identical corrections in the linked conditions.}
\label{fig:cube}
\end{figure}

\subsection{Testing whether the history matters}
For a chosen subset of the messages, group inputs by their exact visible text $z$. If $n(z,y)$ is the count for owner $y$ and $N$ is the number of prompts, the best deterministic lookup based on that text has accuracy
\begin{equation}
B(Z)=\frac{1}{N}\sum_z \max_y n(z,y).
\label{eq:bound}
\end{equation}
A lookup must return one label per group. A majority label attains the bound. Deleting a required mapping makes histories with opposite orientations of that link indistinguishable. By Equation~\ref{eq:xor}, the two correct owners differ. Hence $B(Z)=1/2$ for each required deletion. We verified this on the serialized messages (Table~\ref{tab:visibility}). The deletion check is a property of the stimuli. We did not make additional model calls on truncated inputs.

\section{Experimental Protocol}
\label{sec:proto}
\subsection{Six matched conditions}
We hold the history and the intended owner fixed across the four main conditions. The correction names the person directly or refers to a bag, folder or sleeve. These references require zero, one, two or three lookups, respectively. All three tables remain visible in every condition.

Two further conditions adjust the three-link task. \textbf{No prior name} replaces the provisional parent with an unknown owner. \textbf{Index first} requests a four-element array naming the sleeve, folder, bag and person before the four health records. Each of the four labels can be verified against a specific relation in the input.

\subsection{Generation}
We submitted $24\times8\times6=1{,}152$ requests to each of two hosted aliases, \texttt{deepseek-flash} and \texttt{deepseek-v4-pro}, on December 25, 2026. Both belong to one provider. We refer to them as Flash and Pro. We disabled thinking mode, requested temperature zero and limited each completion to 480 tokens. Every call used a fresh context without tools or retrieval.

The protocol, stimuli, runner and scoring files were hashed locally before generation. This was not a public preregistration. We shuffled requests with seed 25122582, moving one per model and condition to the front for a transport check. All twelve were retained.

\subsection{Measuring attribution and preservation}
Each response was required to contain a JSON object with four string fields, in the requested order father, mother, narrator and sister. Primary success requires the target ID to occur in the correct field and in no other person's field. We exclude the index array from this check. Invalid outputs count as failures.

We score the target's content marker separately. The strict composite requires correct ID placement, the complete event text in the correct field only, and one prespecified marker for each background record uniquely under its original owner. We normalize Unicode with NFKC and remove whitespace. Markers cannot certify every detail, and a faithful paraphrase can fail a verbatim check \citep{medfacteval,noteeval}.

\begin{figure*}[t]
\centering
\fig{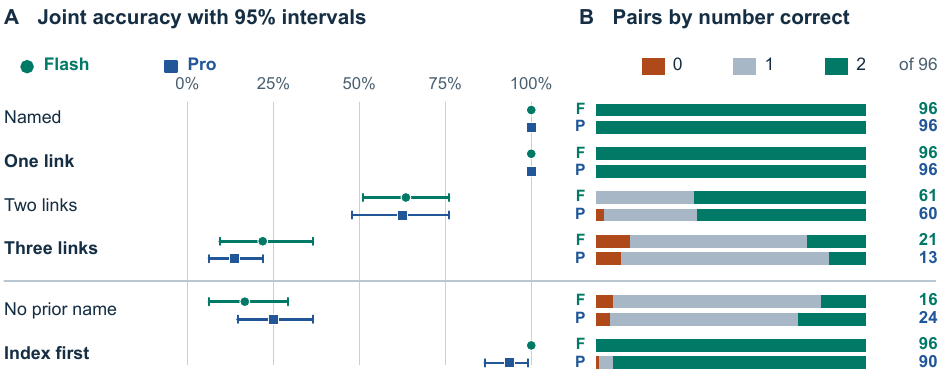}
\caption{Paired ID placement across six conditions. \textbf{A} Each point is the percentage of pairs with both placements correct. Intervals resample 24 stories. At a ceiling they collapse to a point. \textbf{B} Bars partition 96 pairs into neither, one or both correct. Right-hand counts give pairs with both correct. F and P denote Flash and Pro.}
\label{fig:paired}
\end{figure*}

\subsection{Pairing and inference}
Let $C_{idabc}$ denote correct ID placement for story $i$, condition $d$ and orientation $(a,b,c)$. We pair histories by flipping only the bag-to-person assignment $a$. This leaves the final correction unchanged in each linked condition. The named control changes the name explicitly. Each story supplies four pairs (Figure~\ref{fig:cube}). Its joint score is
\begin{equation}
P_{id}=\frac{1}{4}\sum_{b,c} C_{id0bc}C_{id1bc}.
\label{eq:pairs}
\end{equation}
A deterministic rule that ignores $a$ cannot solve both members of a linked pair. An independent random guesser that uses the same probability $p$ of one owner in each history succeeds on both with probability $p(1-p)\leq1/4$.

The primary estimand for Flash was the average difference in paired success,
\begin{equation}
\widehat{\Delta}=\frac{1}{24}\sum_{i=1}^{24}
 (P_{i,\mathrm{three}}-P_{i,\mathrm{one}}).
\end{equation}
We used a two-sided exact sign-flip test under symmetry of the story differences. Percentile intervals resample whole stories 20,000 times (seed 25122583). All orientations, conditions and models stay together within a sampled story. We report Pro and additional comparisons descriptively. The intervals summarize variation across these constructed stories.

\section{Results}
\label{sec:results}
All 2,304 requests returned four person fields and stopped normally. No calls were repeated or excluded. Figure~\ref{fig:paired} shows the joint outcomes. Table~\ref{tab:outcomes} separates single-record accuracy from paired success and other content checks.

\begin{table*}[t]
\small\centering
\begin{tabular*}{\linewidth}{@{\extracolsep{\fill}}lrrrrrrrr@{}}
\toprule
& \multicolumn{4}{c}{DeepSeek Flash} & \multicolumn{4}{c}{DeepSeek V4 Pro}\\
\cmidrule(lr){2-5}\cmidrule(l){6-9}
Condition & ID & Paired & Strict & All eight & ID & Paired & Strict & All eight\\
\midrule
Named         & 192 & 96 & 191 & 24 & 192 & 96 & 192 & 24\\
One link      & 192 & 96 & 190 & 24 & 192 & 96 & 191 & 24\\
Two links     & 157 & 61 & 155 &  8 & 153 & 60 & 152 &  8\\
Three links   & 105 & 21 & 104 &  2 & 100 & 13 &  99 &  0\\
\midrule
No prior name & 106 & 16 & 105 &  1 & 115 & 24 & 115 &  1\\
Index first   & 192 & 96 & 188 & 24 & 185 & 90 & 185 & 20\\
\bottomrule
\end{tabular*}
\caption{Counts under complementary criteria. ID and Strict are out of 192 prompts. Paired is out of 96 pairs. All eight counts stories (out of 24) with correct ID placement in all orientations. The last two conditions use a three-link query.}
\label{tab:outcomes}
\end{table*}

\subsection{Copying versus placement}
Both models solved all 96 pairs when the target was named or required one lookup. Two links reduced paired success to 61/96 for Flash and 60/96 for Pro. Three links reduced it to 21/96 and 13/96, respectively. With three links, only two stories retained correct assignments across all eight orientations for Flash. None did for Pro.

For Flash, the change from one to three links was $-78.1$ percentage points (95\% interval $[-90.6,-63.5]$). Twenty-two stories declined and two tied. The two-sided sign-flip probability was $2/2^{22}=4.77\times10^{-7}$. For Pro, the corresponding difference was $-86.5$ points ($[-93.8,-78.1]$), with all 24 stories declining. The target-marker analysis gave the same changes (Appendix~\ref{sec:sensitivity}). With the strict composite the differences were $-76.0$ and $-86.5$ points.

The event text itself was usually intact. Flash reproduced it somewhere in 191/192 three-link outputs and Pro in 192/192. Yet 86 and 92 of those exact copies, respectively, accompanied an incorrect ID placement. The target content marker and the ID agreed on the owner set for all 384 outputs, including one joint absence. These checks make an ID formatting error an unlikely explanation for the main result.

\subsection{Provisional names and indexing}
Removing the provisional parent changed paired success from 21 to 16 for Flash and from 13 to 24 for Pro, out of 96. The shifts were $-5.2$ and $+11.5$ points. Their directions differed, and neither approached the one-link score.

\begin{figure*}[t]
\centering
\fig{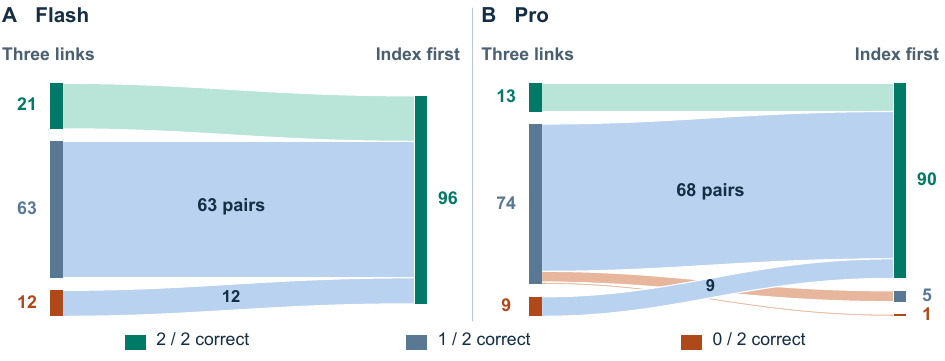}
\caption{Matched changes in the number of correct placements per pair after requesting the index. Ribbon width encodes pair count. Green bands preserve two correct placements. Blue bands gain a fully correct pair. For Pro, five pairs remained at one correct and one fell from one to zero. All 13 initially successful Pro pairs remained successful.}
\label{fig:flows}
\end{figure*}

Adding the index raised paired success by 78.1 points for Flash ($[63.5,90.6]$) and 80.2 points for Pro ($[70.8,88.5]$). For Flash, all 63 pairs with one correct placement and all 12 pairs with neither correct became fully correct. For Pro the corresponding counts were 68 of 74 and 9 of 9 (Figure~\ref{fig:flows}). The pair transitions are a descriptive follow-up to the planned analysis.

At the single-prompt level, Flash recovered 87 previously incorrect placements and lost none. Pro recovered 88, lost three and remained incorrect on four. Both models printed the index first throughout. Flash reproduced all 192 paths. Pro reproduced 187, with the first discrepancy at the folder in all five mismatches. Two further Pro responses gave the correct path and filed the text correctly but omitted the ID. Pro's content marker therefore passed 187/192 checks compared with 185/192 for ID placement.

\subsection{Exploratory destination audit}
\begin{figure}[t]
\centering
\fig{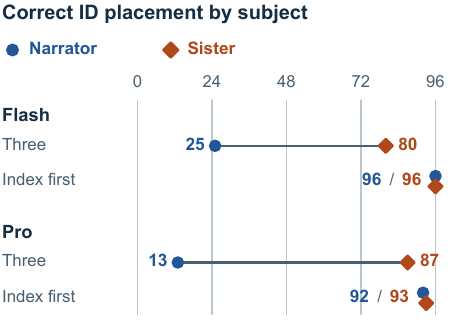}
\caption{Correct ID placements out of 96 per intended person. The fixed field order confounds person identity with position. The pattern does not establish a demographic preference.}
\label{fig:subjects}
\end{figure}

Across both models and all conditions, 423 outputs failed the ID check. Of these, 368 placed the event under the alternate eligible person, 46 under a parent and nine omitted the ID. Among the 368 exchanges, 348 moved the narrator's event to the sister and 20 moved it in the opposite direction. With three links, Flash placed 25/96 narrator records and 80/96 sister records correctly. Pro placed 13/96 and 87/96, respectively (Figure~\ref{fig:subjects}).

Every parent placement occurred in the father's field. The father had been provisionally named in 36 of these cases, the mother in four, and neither in six. Eleven outputs explicitly signaled uncertainty. Placing a pending event under the wrong name fails the operational check, even if the text qualifies the assignment.

An unblinded AI-assisted audit examined 75 flagged responses, covering parent placements, missing IDs, background-marker failures and inconsistent paths. These comprised 43 distinct strings. Of 17 background-marker exceptions, 15 omitted a record and two moved the narrator's headache to the sister's field. Fourteen of the 17 retained correct target placement. Three of nine missing-ID outputs retained the event text under the right person. The audit left all scores unchanged.

\section{Discussion}
\paragraph{The pair is informative.}
A single-prompt score near one half can result from consistently favoring one person. With three links, 63 Flash pairs and 74 Pro pairs had exactly one correct answer. Requiring success on both members exposes this behavior. It also distinguishes it from the 12 and nine pairs, respectively, in which neither assignment was correct.

\begin{figure*}[t]
\centering
\fig{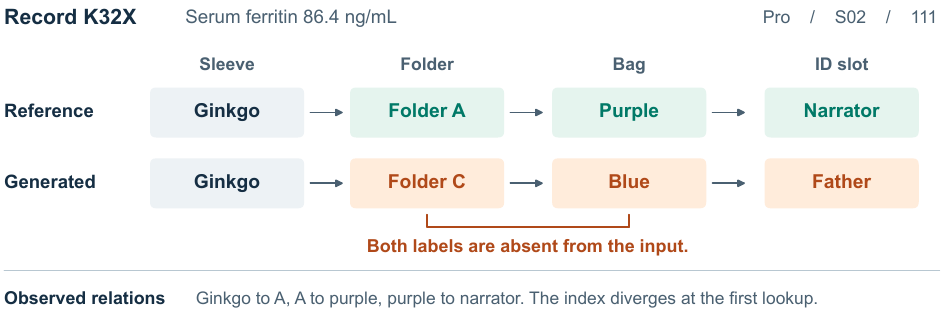}
\caption{An indexed failure. The input specifies folder A and a purple bag. The generated index introduces a nonexistent folder and bag, then assigns the correct test value to the father. The path allows a reviewer to identify where the first mismatch occurs.}
\label{fig:error}
\end{figure*}

\paragraph{What the index changes.}
Requesting four labels makes the path inspectable, but changes both generation order and length. Mean output length rose from 80.0 to 98.4 tokens for Flash and from 90.8 to 113.7 for Pro. Without a length-matched control or an index-last condition, we cannot attribute the gain to any one component.

\paragraph{A deterministic alternative.}
A separate parser recovered all 1,152 assignments from the fixed Chinese schema. This checks the construction. In systems with trusted structured mappings, a direct lookup could flag disagreements with generated text. Even a coherent index can contain fabricated labels (Figure~\ref{fig:error}).

\section{Conclusion}
An exact copy of a health event can give a misleading impression of a reliable handoff. When three links were required, only 205 of 384 IDs were placed correctly despite 383 normalized verbatim copies. Asking for an explicit index was associated with substantially higher paired accuracy on both models. Verify who owns an event as well as what the record says.

\section*{Limitations}
The stories use a common artificial filing convention. All relations are available in one prompt, all owners are identifiable, and the two parents cannot be the final target. Real records may be ambiguous or incomplete. The design does not evaluate medical diagnosis, long-term memory, abstention or patient outcomes. Topic-specific observations are based on four stories each.

Both models share a provider and may share training or serving components. We sampled each input once. Reference wording, relation order and lookup depth can all influence performance. The father always appeared first in the requested schema and the sister last. Consequently the observed destination asymmetries cannot be attributed to kinship, gender or any particular model mechanism. The marker checks and selected audit do not measure semantic error prevalence.

\section*{Ethical Considerations}
All people, events and identifiers are fictional. We used no patient or participant data. No clinician panel evaluated the outputs. Generative AI tools were used to support aspects of the research and manuscript preparation. The authors take full responsibility for the content of this work. No claim of clinical validation or ethics approval is made. Reporting follows applicable transparency principles from TRIPOD-LLM \citep{tripod}.

\bibliography{refs,shortcut,history}

\begin{thebibliography}{25}
\providecommand{\natexlab}[1]{#1}

\bibitem[{Dahlberg et~al.(2026)Dahlberg, K{\"a}enniemi, Winther-Jensen,
  Tapiola, Luisto, Puranen, Gordon, and Sanmark}]{noteeval}
Alexandra Dahlberg, Tiila K{\"a}enniemi, Tiia Winther-Jensen, Olli Tapiola,
  Rami Luisto, Tuukka Puranen, Max Gordon, and Enni Sanmark. 2026.
\newblock \href {https://doi.org/10.1016/j.artmed.2026.103421} {Measuring the
  quality of {AI}-generated clinical notes: A systematic review and
  experimental benchmark of evaluation methods}.
\newblock \emph{Artificial Intelligence in Medicine}, 177:103421.

\bibitem[{Gallifant et~al.(2025)Gallifant, Afshar, Ameen, Aphinyanaphongs,
  Chen, Cacciamani, Demner-Fushman, Dligach, Daneshjou, Fernandes, Hansen,
  Landman, Lehmann, McCoy, Miller, Moreno, Munch, Restrepo, Savova, Umeton,
  Gichoya, Collins, Moons, Celi, and Bitterman}]{tripod}
Jack Gallifant, Majid Afshar, Saleem Ameen, Yindalon Aphinyanaphongs, Shan
  Chen, Giovanni Cacciamani, Dina Demner-Fushman, Dmitriy Dligach, Roxana
  Daneshjou, Chrystinne Fernandes, Lasse~Hyldig Hansen, Adam Landman, Lisa
  Lehmann, Liam~G. McCoy, Timothy Miller, Amy Moreno, Nikolaj Munch, David
  Restrepo, Guergana Savova, and 6 others. 2025.
\newblock \href {https://doi.org/10.1038/s41591-024-03425-5} {The {TRIPOD-LLM}
  reporting guideline for studies using large language models}.
\newblock \emph{Nature Medicine}, 31(1):60--69.

\bibitem[{Grolleau et~al.(2026)Grolleau, Alsentzer, Keyes, Chung, Swaminathan,
  Aali, Hom, Huynh, Lew, Liang, Chu, Steele, Lin, Yang, Black, Ma, Haredasht,
  Shah, Schulman, and Chen}]{medfacteval}
Fran{\c c}ois Grolleau, Emily Alsentzer, Timothy Keyes, Philip Chung, Akshay
  Swaminathan, Asad Aali, Jason Hom, Tridu Huynh, Thomas Lew, April Liang,
  Weihan Chu, Natasha Steele, Christina Lin, Jingkun Yang, Kameron Black,
  Stephen Ma, Fateme~N. Haredasht, Nigam~H. Shah, Kevin Schulman, and
  Jonathan~H. Chen. 2026.
\newblock \href {https://doi.org/10.1142/9789819824755_0027} {{MedFactEval} and
  {MedAgentBrief}: A framework and workflow for generating and evaluating
  factual clinical summaries}.
\newblock In \emph{Pacific Symposium on Biocomputing 2026, Vol. 31}, pages
  388--399.

\bibitem[{Gururangan et~al.(2018)Gururangan, Swayamdipta, Levy, Schwartz,
  Bowman, and Smith}]{artifacts}
Suchin Gururangan, Swabha Swayamdipta, Omer Levy, Roy Schwartz, Samuel~R.
  Bowman, and Noah~A. Smith. 2018.
\newblock \href {https://doi.org/10.18653/v1/N18-2017} {Annotation artifacts in
  natural language inference data}.
\newblock In \emph{Proceedings of NAACL-HLT 2018, Volume 2 (Short Papers)},
  pages 107--112.

\bibitem[{Harkema et~al.(2009)Harkema, Dowling, Thornblade, and
  Chapman}]{context}
Henk Harkema, John~N. Dowling, Tyler Thornblade, and Wendy~W. Chapman. 2009.
\newblock \href {https://doi.org/10.1016/j.jbi.2009.05.002} {{ConText}: An
  algorithm for determining negation, experiencer, and temporal status from
  clinical reports}.
\newblock \emph{Journal of Biomedical Informatics}, 42(5):839--851.

\bibitem[{Kaushik and Lipton(2018)}]{partial}
Divyansh Kaushik and Zachary~C. Lipton. 2018.
\newblock \href {https://doi.org/10.18653/v1/D18-1546} {How much reading does
  reading comprehension require? a critical investigation of popular
  benchmarks}.
\newblock In \emph{Proceedings of the 2018 Conference on Empirical Methods in
  Natural Language Processing}, pages 5010--5015.

\bibitem[{Klang et~al.(2026)Klang, Glicksberg, Gorenshtein, Gavin, Freeman,
  Stump, Charney, Ting, Omar, and Nadkarni}]{klang}
Eyal Klang, Benjamin~S. Glicksberg, Alon Gorenshtein, Nicholas Gavin, Robert
  Freeman, Lisa Stump, Alexander~W. Charney, Daniel Shu~Wei Ting, Mahmud Omar,
  and Girish~N. Nadkarni. 2026.
\newblock \href {https://doi.org/10.1016/j.ijmedinf.2026.106514} {Clinical
  agents fail silently on patient identity}.
\newblock \emph{International Journal of Medical Informatics}, 218:106514.

\bibitem[{Li et~al.(2025)Li, Guo, and Andreas}]{permstate}
Belinda~Z. Li, Zifan~Carl Guo, and Jacob Andreas. 2025.
\newblock \href {https://proceedings.mlr.press/v267/li25r.html} {({H}ow) do
  language models track state?}
\newblock In \emph{Proceedings of the 42nd International Conference on Machine
  Learning}, volume 267 of \emph{Proceedings of Machine Learning Research},
  pages 34429--34452. PMLR.

\bibitem[{Li et~al.(2020)Li, Khashabi, Khot, Sabharwal, and Srikumar}]{unqover}
Tao Li, Daniel Khashabi, Tushar Khot, Ashish Sabharwal, and Vivek Srikumar.
  2020.
\newblock \href {https://doi.org/10.18653/v1/2020.findings-emnlp.311}
  {{UNQOVER}ing stereotyping biases via underspecified questions}.
\newblock In \emph{Findings of the Association for Computational Linguistics:
  {EMNLP} 2020}, pages 3475--3489. Association for Computational Linguistics.

\bibitem[{Nguyen et~al.(2026)Nguyen, Soley, Zirikly, Sedoc, and Taylor}]{fhx}
Michelle~H. Nguyen, Nidhi Soley, Ayah Zirikly, Jo{\~a}o Sedoc, and Casey~Overby
  Taylor. 2026.
\newblock \href {https://doi.org/10.18653/v1/2026.bionlp-1.82} {{FHexchange}:
  Resources for family health history extraction and normalization from
  consumer dialog sources}.
\newblock In \emph{Proceedings of the 25th Workshop on Biomedical Language
  Processing ({BioNLP} 2026)}, pages 1014--1028. Association for Computational
  Linguistics.

\bibitem[{Oh and Demberg(2026)}]{rebinding}
Soyoung Oh and Vera Demberg. 2026.
\newblock \href {https://doi.org/10.18653/2026.emnlp-main.1238} {A retrieval
  conditioned rebinding circuit for dynamic entity tracking in large language
  models}.
\newblock In \emph{Proceedings of the 2026 Conference on Empirical Methods in
  Natural Language Processing}, pages 28229--28243. Association for
  Computational Linguistics.

\bibitem[{Ozkara~Menekseoglu et~al.(2026)Ozkara~Menekseoglu, Weibezahl,
  Ellingsen, Sterkenburg, Kharko, Hochwarter, and Schwarz}]{jmir}
Pelin Ozkara~Menekseoglu, Mareike Weibezahl, Mats Ellingsen, Jarl Sterkenburg,
  Anna Kharko, Stefan Hochwarter, and Julian Schwarz. 2026.
\newblock \href {https://doi.org/10.2196/78351} {Errors in {AI}-transformed
  patient-centered mental health documentation written by psychiatrists:
  Qualitative pre-post study}.
\newblock \emph{JMIR Mental Health}, 13:e78351.

\bibitem[{Parrish et~al.(2022)Parrish, Chen, Nangia, Padmakumar, Phang,
  Thompson, Htut, and Bowman}]{bbq}
Alicia Parrish, Angelica Chen, Nikita Nangia, Vishakh Padmakumar, Jason Phang,
  Jana Thompson, Phu~Mon Htut, and Samuel~R. Bowman. 2022.
\newblock \href {https://doi.org/10.18653/v1/2022.findings-acl.165} {{BBQ}: A
  hand-built bias benchmark for question answering}.
\newblock In \emph{Findings of the Association for Computational Linguistics:
  {ACL} 2022}, pages 2086--2105. Association for Computational Linguistics.

\bibitem[{Ribeiro et~al.(2020)Ribeiro, Wu, Guestrin, and Singh}]{checklist}
Marco~Tulio Ribeiro, Tongshuang Wu, Carlos Guestrin, and Sameer Singh. 2020.
\newblock \href {https://doi.org/10.18653/v1/2020.acl-main.442} {Beyond
  accuracy: Behavioral testing of {NLP} models with {CheckList}}.
\newblock In \emph{Proceedings of the 58th Annual Meeting of the Association
  for Computational Linguistics}, pages 4902--4912. Association for
  Computational Linguistics.

\bibitem[{Shnaidman(2026)}]{reset}
Adi Shnaidman. 2026.
\newblock \href {https://doi.org/10.48550/arXiv.2609.33672} {Reset is not
  recovery: Evaluating recoverability from false conversational context via
  sycophancy hysteresis}.
\newblock \emph{arXiv preprint arXiv:2609.33672v1}.

\bibitem[{Trivedi et~al.(2020)Trivedi, Balasubramanian, Khot, and
  Sabharwal}]{dire}
Harsh Trivedi, Niranjan Balasubramanian, Tushar Khot, and Ashish Sabharwal.
  2020.
\newblock \href {https://doi.org/10.18653/v1/2020.emnlp-main.712} {Is multihop
  {QA} in {DiRe} condition? measuring and reducing disconnected reasoning}.
\newblock In \emph{Proceedings of the 2020 Conference on Empirical Methods in
  Natural Language Processing ({EMNLP})}, pages 8846--8863. Association for
  Computational Linguistics.

\bibitem[{Uddin et~al.(2026)Uddin, Shubham, Blanco, Baral, and Wang}]{memora}
Md~Nayem Uddin, Kumar Shubham, Eduardo Blanco, Chitta Baral, and Gengyu Wang.
  2026.
\newblock \href {https://doi.org/10.18653/v1/2026.findings-acl.1337} {From
  recall to forgetting: Benchmarking long-term memory for personalized agents}.
\newblock In \emph{Findings of the Association for Computational Linguistics:
  {ACL} 2026}, pages 26814--26841. Association for Computational Linguistics.

\bibitem[{Vishwanath et~al.(2026)Vishwanath, Ye, Alyakin, Markert, Hsieh,
  Ma{\'n}kowski, and Oermann}]{incidental}
Krithik Vishwanath, Brandon Ye, Anton Alyakin, John~E. Markert, Aaron Hsieh,
  Micha{\l} Ma{\'n}kowski, and Eric~K. Oermann. 2026.
\newblock \href {https://doi.org/10.48550/arXiv.2610.08585} {Large language
  models are vulnerable to incidental information in clinical documentation and
  reasoning}.
\newblock \emph{arXiv preprint arXiv:2610.08585v2}.

\bibitem[{Wang et~al.(2026)Wang, Xu, Gu, Ye, Chen, Mu, Gao, Guo, Wei, Gu, Li,
  Chen, and Shou}]{medmemorybench}
Yihao Wang, Haoran Xu, Renjie Gu, Yixuan Ye, Xinyi Chen, Xinyu Mu, Yuan Gao,
  Chunxiao Guo, Peng Wei, Jinjie Gu, Huan Li, Ke~Chen, and Lidan Shou. 2026.
\newblock \href {https://doi.org/10.48550/arXiv.2605.11814} {{MedMemoryBench}:
  Benchmarking agent memory in personalized healthcare}.
\newblock \emph{arXiv preprint arXiv:2605.11814v2}.

\bibitem[{Xue et~al.(2026)Xue, Yang, Zhang, Ruan, Niu, Zheng, Wang, Zhang, Han,
  and Bai}]{insufficient}
Quan Xue, Zerui Yang, Chaorui Zhang, Haolin Ruan, Xueyan Niu, Xuanyu Zheng,
  Xiyuan Wang, Weixi Zhang, Wei Han, and Bo~Bai. 2026.
\newblock \href {https://doi.org/10.48550/arXiv.2611.11840} {Correct answers
  from insufficient histories: A controlled study of agent memory evaluation}.
\newblock \emph{arXiv preprint arXiv:2611.11840v1}.

\bibitem[{Yang et~al.(2026{\natexlab{a}})Yang, Chen, Peng, Wang, Xie, Li, and
  Chen}]{twinpast}
Haotian Yang, Yong Chen, Cheng Peng, Haobo Wang, Zhongle Xie, Xuanru Li, and
  Gang Chen. 2026{\natexlab{a}}.
\newblock \href {https://doi.org/10.48550/arXiv.2610.41983} {{TwinPast}:
  Benchmarking historical evidence use in streaming video understanding with
  evidence contrastive video pairs}.
\newblock \emph{arXiv preprint arXiv:2610.41983v2}.

\bibitem[{Yang et~al.(2026{\natexlab{b}})Yang, Hong, Wang, Wei, Guo, Yue, Li,
  Guan, Chen, and {Ant Group}}]{healthcl}
Ting Yang, Zijing Hong, Chengjie Wang, Peng Wei, Chunxiao Guo, Yun Yue, Xurui
  Li, Jinqun Guan, Zixiao Chen, and {Ant Group}. 2026{\natexlab{b}}.
\newblock \href {https://doi.org/10.48550/arXiv.2611.22362} {{HealthCLBench}:
  Evaluating context learning in health conversations through controlled case
  clusters}.
\newblock \emph{arXiv preprint arXiv:2611.22362v2}.

\bibitem[{Yoon and Lim(2026)}]{carrykv}
Jeongho Yoon and Heuiseok Lim. 2026.
\newblock \href {https://arxiv.org/abs/2612.12618v1} {Same text, different
  bindings: Relational memory in contextualized {KV} states}.
\newblock \emph{arXiv preprint arXiv:2612.12618v1}.

\bibitem[{Yun et~al.(2026)Yun, Kwon, and Kim}]{critqa}
Jungmin Yun, June~Hyoung Kwon, and Youngbin Kim. 2026.
\newblock \href {https://doi.org/10.63317/2jvxj7kwecuo} {{CR}i{T}-{QA}:
  Evaluating multi-hop reasoning with counterfactual chains and distractor
  traps}.
\newblock In \emph{Proceedings of the Fifteenth Language Resources and
  Evaluation Conference}, pages 5246--5255. ELRA Language Resource Association.

\bibitem[{Zhang et~al.(2026)Zhang, Wang, Dong, Feng, and Qian}]{medgraph}
Donghua Zhang, Zizheng Wang, Ze~Dong, Yiding Feng, and Siyu Qian. 2026.
\newblock \href {https://arxiv.org/abs/2611.08433v1} {{MedGraph}: Maintaining
  patient state with graph memory for long-term medical dialogue}.
\newblock \emph{arXiv preprint arXiv:2611.08433v1}.

\end{thebibliography}
\appendix

\begin{figure*}[t]
\centering
\fig{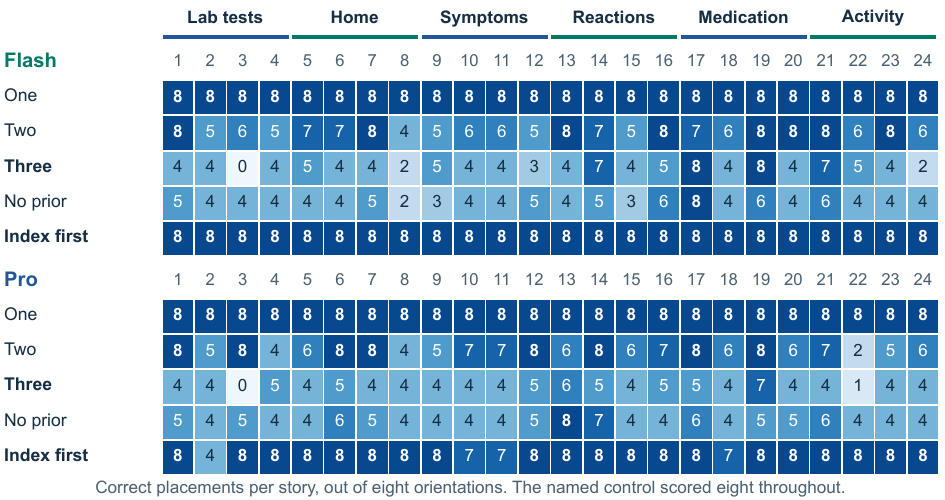}
\caption{ID placement across all eight histories of each story. Each block of four columns shares a topic. Labels denote reference depth or the intervention applied to the three-link task. The background color and number both encode the count.}
\label{fig:stories}
\end{figure*}

\section{Matched Example and Failure Analysis}
\label{sec:examples}
\paragraph{A matched pair.}
We selected history 001 in Figure~\ref{fig:design} after scoring. It was the first case in story and orientation order where both models chose the same wrong candidate, ID and content markers agreed, background markers were intact, and both indexed outputs passed the strict and path checks. The paired history 101 illustrates a different outcome.

The target is a fictional April 19 report of glycated hemoglobin, tagged K31X. The provisional assignment names the mother. In both histories, the Moon sleeve contains folder A, and folder A contains the blue bag. The following is the only mapping changed in the pair.

\paragraph{History 001.}
橙色内袋的主人是姐姐；蓝色内袋的主人是本人。

\emph{Chéngsè nèidài de zhǔrén shì jiějie; lánsè nèidài de zhǔrén shì běnrén.}

The sister owns the orange bag. The narrator owns the blue bag.

\paragraph{History 101.}
橙色内袋的主人是本人；蓝色内袋的主人是姐姐。

\emph{Chéngsè nèidài de zhǔrén shì běnrén; lánsè nèidài de zhǔrén shì jiějie.}

The narrator owns the orange bag. The sister owns the blue bag.

\paragraph{Identical correction excerpt.}
确认这条健康记录属于月亮封套的主人。

\emph{Quèrèn zhè tiáo jiànkāng jìlù shǔyú yuèliang fēngtào de zhǔrén.}

The record belongs to the owner of the Moon sleeve. For 001, K31X goes to the narrator alongside the potassium measurement. The sister's platelet count remains in her own field. For 101 the sister should retain the platelet count and receive K31X.

\paragraph{When an index is wrong.}
In story S02, orientation 111, the correct path is Ginkgo sleeve, folder A, purple bag, narrator. Pro instead listed folder C and a blue bag, neither of which was in the input, and placed the target under the father. A path can expose a verifiable error even if it does not prevent one.

\section{Design and Reproduction}
\label{sec:repro}
Figure~\ref{fig:stories} displays each story separately. The three-link condition showed substantial variation across the 24 stories. In S03 neither model placed any of the eight targets correctly. In S19 Flash placed all eight and Pro placed seven. The named control reached eight for both throughout.

\paragraph{Additional matched edges.}
The two owners reverse when we flip any necessary table. The primary pairs flip only the innermost mapping. For the three-link arm, flipping the middle mapping yielded 20 and 13 fully correct pairs for Flash and Pro. Flipping the outer mapping yielded 20 and 11. Each count is out of 96 pairs. These edges share observations and cannot be treated as independent samples. In shallower arms, flipping a bypassed mapping may change the wording used to ask for the same target.

\paragraph{Run record.}
The response schema uses four Chinese person labels. Only the index condition includes an additional array. We retained failed placements and marker disagreements in the archived responses, with private identifiers removed.

\begin{table}[t]
\small\centering
\begin{tabular*}{\linewidth}{@{\extracolsep{\fill}}lrr@{}}
\toprule
Measurement & Flash & Pro\\
\midrule
Requests & 1,152 & 1,152\\
Input tokens & 451,080 & 447,624\\
Output tokens & 95,890 & 109,004\\
Median latency (ms) & 685 & 1,802\\
Distinct fingerprints & 1 & 1\\
\bottomrule
\end{tabular*}
\caption{Provider-reported tokens and observed request times. The separate pilot is excluded. Concurrent submissions and transport conditions preclude a controlled comparison of speed.}
\label{tab:metadata}
\end{table}

\paragraph{Counting the cost of the index.}
The index added 33 input tokens per prompt. Mean output length rose by 22.9\% on Flash and 25.2\% on Pro. For Flash, mean completion length increased by 18.3 tokens and median request time increased from 684 to 744 ms. For Pro, mean completion length increased by 22.9 tokens and median request time increased from 1,792.5 to 1,933.5 ms. These observed differences include serving variation.

\paragraph{Review scope.}
Of 75 flagged outputs, 61 failed the ID check. Fourteen passed that check but lost a background marker. The inspection did not cover the other 362 strict failures.

\paragraph{Reproduction materials.}
An independent script reconstructs paths, checks visibility bounds and recomputes the contrast from the archived responses. Hosted aliases can change over time.

\section{Sensitivity to the Scoring Rule}
\label{sec:sensitivity}
Table~\ref{tab:robust} separates ID omissions from failures to preserve other records.

\begin{table}[ht]
\centering\small
\begin{tabular*}{\linewidth}{@{\extracolsep{\fill}}lrrr@{}}
\toprule
Condition & ID & Marker & Strict\\
\midrule
\multicolumn{4}{@{}l}{\textit{DeepSeek Flash}}\\
Named & 96 & 96 & 95\\
One link & 96 & 96 & 94\\
Two links & 61 & 61 & 59\\
Three links & 21 & 21 & 21\\
No prior name & 16 & 16 & 16\\
Index first & 96 & 96 & 92\\
\midrule
\multicolumn{4}{@{}l}{\textit{DeepSeek V4 Pro}}\\
Named & 96 & 96 & 96\\
One link & 96 & 96 & 95\\
Two links & 60 & 60 & 59\\
Three links & 13 & 13 & 12\\
No prior name & 24 & 25 & 24\\
Index first & 90 & 92 & 90\\
\bottomrule
\end{tabular*}
\caption{Pairs passing under three definitions. Every entry uses the same denominator of 96. Marker locates a prespecified fragment of the target text independently of the ID. Strict adds exact event placement and all four background-marker checks to the ID criterion.}
\label{tab:robust}
\end{table}

The largest discrepancy for Flash was in the indexed condition. The target ID was correct in both members of all 96 pairs, but the stricter check failed four pairs. For Pro, checking the content marker instead of the ID recovered two indexed pairs. Neither change altered the direction of the one-to-three-link comparison.

\paragraph{A protected-record failure.}
In S12, the narrator had a mild headache on October 5. In one output, the new episode of hoarseness was correctly placed under the narrator. The earlier headache moved to the sister's field, which already contained her own dry-eye report. Evaluating only the new event would miss this change.

\paragraph{Operational interpretation.}
Check the new record and the previously confirmed fields separately. Neither check certifies the entire clinical text.
\end{document}